\documentclass[12pt]{article}

\usepackage[
    a4paper,
    left=1in,
    right=1in,
    top=0.8in,
    bottom=0.8in
]{geometry}
\usepackage[utf8]{inputenc}
\usepackage[pagewise]{lineno}
\usepackage[table,dvipsnames]{xcolor}
\usepackage{graphicx}
\usepackage{tikz}
\usepackage{pdflscape}
\graphicspath{{./figures/}}
\usepackage{hyperref}

\hypersetup{
    colorlinks=true,
    citecolor=blue!60!black,
    linkcolor=black,
    urlcolor=black
}

\usepackage{array}
\usepackage{booktabs}
\usepackage{multirow}
\usepackage{caption}
\usepackage{subcaption}
\usepackage{amsmath,amsthm,amssymb}
\usepackage{authblk}
\usepackage{verbatim}
\usepackage{fancyvrb}
\usepackage{enumerate}
\usepackage{relsize}
\usepackage{float}
\usepackage{algorithm}
\usepackage{algpseudocode}
\usepackage[authoryear,round]{natbib}

\AtBeginDocument{%
    \setlength{\abovedisplayskip}{10pt}
    \setlength{\belowdisplayskip}{10pt}
    \setlength{\abovedisplayshortskip}{2pt}
    \setlength{\belowdisplayshortskip}{2pt}
}

\DeclareMathOperator*{\argmin}{arg\,min}

\theoremstyle{plain}

\theoremstyle{definition}

\newtheorem{defi}{Definition}

\newtheorem{rema}{Remark}
\newtheorem{alg}{Algorithm}

\newfloat{algbox}{tbp}{lop}

\title{\vspace{-1em} Interpretable and Sparse Surrogate Biomarker Discovery}

\author{
    Maximilian Schuessler\textsuperscript{1*} \quad
    Min Woo Sun\textsuperscript{1*} \quad Jonathan Taylor\textsuperscript{2} \\
    Naryeong Kim\textsuperscript{1} \quad 
    Kathleen E. Houlahan\textsuperscript{3} \quad
    Robert Tibshirani\textsuperscript{1,2} \\ 
    \bigskip
    \small \textsuperscript{1}Department of Biomedical Data Science, Stanford University, Stanford, CA\\
    \small \textsuperscript{2}Department of Statistics, Stanford University, Stanford, CA; \\
    \small \textsuperscript{3}Department of Biochemistry and Biomedical Sciences \& Centre for Discovery in Cancer Research, McMaster University, Canada; \textsuperscript{*}Both authors contributed equally.
}

\date{\vspace{-1em}\small \today}
\usepackage{setspace}

\begin{document}
\maketitle
\vspace{-2em}
\begin{abstract}
Robust feature selection and biomarker discovery remain central challenges in statistical learning, with direct implications for reliable and interpretable prediction in biomedicine and beyond. While supervised statistical learning has primarily focused on identifying sets of optimal predictors (target features), the discovery of surrogate features, i.e., those that carry meaningful signal while being correlated with target features, remains an understudied problem. Here, we develop a post-fitting algorithm using the Lasso and its univariate-guided extension uniLasso to identify surrogate features that preserve predictive performance when substituted for their targets. The algorithm searches a pool of inactive (previously observed but not selected) or newly presented (e.g. from a new data modality) surrogate candidate features, while allowing for the effect of the remaining target features. After removing a given target from the model, it introduces each surrogate candidate in turn and evaluates the resulting model based on a chosen loss function. Because a surrogate must occupy its target's role within a multivariate baseline model, the algorithm prioritizes features carrying genuine signal that overlaps with that of the target feature. This enables sparse and interpretable mappings between individual targets and their surrogates. We further develop a surrogate-specific selective inference approach that accounts for variability in target selection and is applicable to searches among both previously observed and newly available candidate features. Finally, we evaluate our approach in simulations and a large breast cancer study, where our algorithm identifies several previously validated genomic biomarkers as surrogates for the RNA expression of their corresponding genes.
\end{abstract}


\section{Introduction}
Reliable feature selection and biomarker discovery remain fundamental challenges in statistical learning and are central to developing interpretable models for disease subtyping and risk prediction in biology and medicine. In oncology, for example, researchers frequently seek to identify biomarkers that predict a patient’s risk of disease recurrence or progression \citep{doi:10.1056/NEJMoa1804710, Sparano2024LateRecurrence, doi:10.1200/JCO.2008.18.1370}. In these high-stakes settings, strong predictive performance alone is insufficient as clinical use also requires understanding which molecular or clinical factors explain the predicted risk. In practice, identifying prognostic variables frequently begins by fitting a prediction model amenable to feature selection. By inspecting the coefficients, researchers may select a set of predictors (hereafter referred to as target features) from a potentially large pool of candidates. Once a biologically plausible set of predictors is identified, researchers may consider the model ready for validation. Here, we argue that proceeding too quickly may overlook a question of both statistical and practical importance: could any selected feature be replaced by a feature from the same or another variable set (e.g., another data modality) while maintaining or even improving predictive performance?

\subsection{Surrogate Features in Biology, Medicine, and Beyond}

In many real-world applications, predictive information may not be unique to a single feature. Rather, multiple features may share predictive signal, such that if a prediction model selects one of them (the target feature), another acts as an effective ``surrogate'' for the selected feature. Features that carry such overlapping predictive information may reflect a shared underlying signal that may be relevant in many areas. For example, when predicting the risk of cancer recurrence, multiple members of the same molecular pathway that drives the aggressiveness of a tumor may carry similar prognostic information \citep{10.1093/bioinformatics/bth469, Statnikov_2010, Houlahan_2025}. Understanding relationships among predictive features is relevant from both biological and statistical perspectives. Biologically, these relationships may help explain why different biomarkers carry overlapping prognostic information. Statistically, this overlap can contribute to instability in the selected feature set, for example, when using the Lasso for feature selection \citep{10.1111/rssb.12265, zhao2006model, tibshirani1996regression}. Choosing between these alternatives can also involve trade-offs in measurement cost, availability,  stability, and model generalizability. Thus, while choosing one feature over another may initially seem a secondary concern, it may have important ramifications.

As multimodal data become increasingly available, surrogate relationships may extend across molecular readouts. For example, DNA-derived features such as copy number alterations (CNAs, i.e. gains or losses of gene copies) may capture predictive information similar to that provided by RNA profiling \citep{Houlahan_2025}. Identifying effective surrogates could reduce reliance on RNA expression measurements, which are sensitive to degradation, batch effects, and stringent sample-handling requirements, while making use of increasingly available and affordable sequencing infrastructure \citep{10.1093/bioinformatics/bth469, Statnikov_2010, curtis_2012, Houlahan_2025, cuppen2022implementation}. This may help develop sequencing-based alternatives to RNA expression-based gene signatures without materially reducing predictive performance. Our study focuses on this application specifically for breast cancer based on prior work by \citet{Houlahan_2025}.

Beyond biomedical applications, identifying surrogate features may also be relevant for economic modelling, e.g. when predicting house prices from property attributes \citep{Mullainathan_2017}. In ecological forecasting, distinct but closely related physical variables may carry overlapping signal for anticipating coral reef damage or bleaching \citep{Hughes_2017, Gove_2023}. Finally, the study of surrogate features may also apply to research on life outcomes, e.g. when predicting educational achievement \citep{doi:10.1073/pnas.1915006117}.

\begin{figure}[H]
  \centering
  \includegraphics[width=0.9\textwidth]{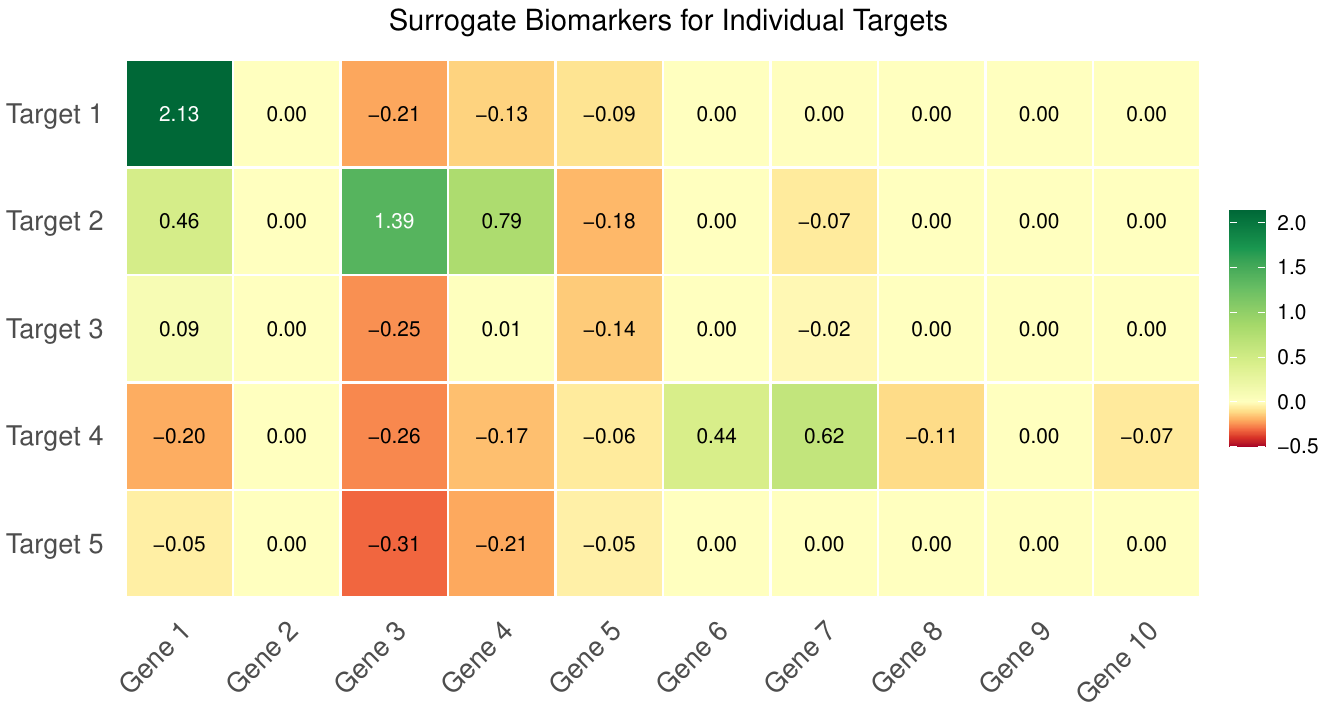}
  \caption{\textbf{Search for Surrogate Features for a Set of Target Biomarkers}. In this illustrative example, the active features of a Lasso model fitted on one data modality define the targets (rows). Each target is removed in turn, and the model is refitted with each surrogate candidate (columns) from a second data modality. Cells show the reduction in cross-validated mean squared error relative to the model without the target. Green indicates clear benefits in recovering predictive performance, yellow little or no recovery, and red increased error, potentially due to multicollinearity when a candidate acts as a surrogate for another target.}
\label{fig:surrogate_search_illustration} 
\end{figure}

In this study, we present a surrogate search algorithm that, given a set of target features, seeks to identify and rank potential surrogates for each target. Figure \ref{fig:surrogate_search_illustration} illustrates the approach in a simulated setting. First, a sparse prediction model (here the Lasso) is fitted and its active set used to define the target set. Each target is then removed in turn and replaced by individual candidate surrogates, with the remaining target features still available to the model. This allows us to directly identify which surrogate candidates may recover the predictive performance lost when the target is removed.

\subsection{Related Work}
A substantial body of research on feature selection and importance has sought to identify informative predictors and develop sparse, stable, and interpretable models \citep{guyon2003introduction, Tibshirani_2011, Strobl_2008, JMLR:v20:18-760}. One stream examines feature selection and relevance within a specific statistical model, where coefficients are interpreted in the context of that model \citep{doi:10.1137/16M1097717, 10.1111/rssb.12265}.  In parallel, a series of model-agnostic approaches have emerged, including leave-one-covariate-out (LOCO) methods \citep{Lei_2018} and Shapley values \citep{lundberg2017unified, Shapley_1988}, which enable the assessment of an individual feature's contribution across model classes, i.e. irrespective of the underlying model.

A related research stream, building on Breiman's notion of the Rashomon effect \citep{Breiman_2001}, examines how models within the same class can rely on different feature sets while achieving comparable predictive performance \citep{Dong_2020, JMLR:v20:18-760}. For example, \citet{JMLR:v20:18-760} formalize to what extent models rely on sets of variables. Finally, in work closest to ours, \citet{guan2020post} propose a ``Next-Door'' analysis, which assesses whether a selected feature is indispensable by removing it and refitting the model using all remaining predictors. While these approaches effectively assess the importance of a feature or the relevance of alternative feature sets, they do not directly map individual target features to a potentially large set of surrogate candidates.

\subsection{Proposed Work and Contributions}
Here, we develop a statistical approach to identify suitable surrogate candidates for a given target variable within the context of a baseline model. Specifically, we build a sparse reference model and perform an iterative search for surrogates that recover comparable predictive signal while maintaining sparsity and low false-positive rates. We refer to this approach as the ``surrogate search algorithm'' and make several contributions:

\begin{enumerate}
   \setlength{\itemsep}{0pt}
    \setlength{\parskip}{0pt}
    \setlength{\parsep}{0pt}
    \item[(a)] First, our algorithm identifies surrogates for a given target \emph{conditionally} on the remaining target features. Thus, we pose a conditional question: ``Does a surrogate candidate recover the contribution of a given target feature when the other members of the active set remain in the model?'' By requiring a surrogate to occupy the role of its target \emph{within the context of a multivariate baseline model}, our algorithm prioritizes features carrying genuine signal in relation to a target and outcome. 
    \item[(b)] By leveraging the Lasso and the uniLasso, our algorithm builds on learners that are highly interpretable, sparse, and applicable to high-dimensional settings in which the number of covariates may exceed the sample size. The method further accommodates continuous, categorical, and time-to-event outcomes, and enables surrogate searches across data modalities.
    \item[(c)] We demonstrate our method in breast cancer, where we identify several previously validated biomarkers as surrogates for features in gene signatures associated with breast cancer subtypes. Our application also highlights the advantages over naive correlation-based surrogate search.
    \item[(d)] We develop a selective inference approach to assess evidence for surrogate relationships in a model-based framework. Specifically, we account for the variability in target selection and address situations in which targets and surrogate candidates may come from the same set of features or different data modalities.
\end{enumerate}

\section{Set-up and Problem Statement}
We consider a supervised prediction task in which we wish to predict an outcome
$y \in \mathbb{R}^{n}$ from a set of features
$X = [x_1, x_2, \dots, x_p] \in \mathbb{R}^{n \times p}$,
observed over units $i = 1, 2, \dots, n$. Our aim is to develop a model that
predicts $y$ from $X$ with reasonable performance, that is, one that approximates
the conditional expectation $\mathbb{E}[Y \mid X]$, while identifying the
features that are most predictive of the response. 

In this work we focus on the standard linear regression setting
\begin{equation}
    y = X \beta + \epsilon,
\end{equation}
where $\beta \in \mathbb{R}^{p}$ is the coefficient vector, and $\epsilon \in \mathbb{R}^{n}$ is a noise term. We further ``bet on sparsity'' \citep{Hastie_2001, hastie2015statistical}: we assume that the solution to our problem is sparse, i.e., that the underlying support of this model can be approximated with a relatively small active set (non-zero coefficients). 

Starting from this sparse solution, we further assume that it is possible to replace a member of the active set while maintaining comparable performance. More precisely, given an active set $\mathcal{A}$, we posit that at least one active feature $j \in \mathcal{A}$ may be replaced by an inactive (or previously unseen) surrogate candidate $k \in \mathcal{C}$ to recover some of the performance lost when $j$ is removed. The candidate set $\mathcal{C}$ contains features outside the active set, either from $X$ or from an additional feature set $Z$ presented to the model \emph{a posteriori}. The replacement or surrogate model has feature set
\[
    F_{j,k} = (\mathcal{A} \setminus \{j\}) \cup \{k\}.
\]
In particular, such a replacement may preserve the original model's
predictive performance without substantial loss. We formalize this substitution property through the notion of a
\emph{target} (Definition~\ref{defi:Target}) and its corresponding 
\emph{surrogate} (Definition~\ref{defi:Surrogate}) feature.

\begin{defi}\label{defi:Target}
\emph{(Target Feature).} A \emph{target feature} is a feature, or a
derived combination of features, that carries information about the
outcome $y$, in the sense that its coefficient in the true outcome
model is nonzero.
\end{defi}

\begin{defi} \label{defi:Surrogate}
\emph{(Surrogate Feature).} A \emph{surrogate feature} is a feature (or
 derived combination of features) that is associated with a target feature
and carries information about the outcome $y$, such that it can replace the
target in the outcome model while recovering at least some predictive
performance.
\end{defi}

\begin{rema} In the literature, the term  ``surrogate features'' is sometimes used in the sense of \textit{surrogate endpoints} or outcomes which denote a variable or outcome that fully or partly represents the relationship between an intervention (e.g. a medical treatment) and a true endpoint such that the outcome is independent of the treatment, conditional on the surrogate variable \citep{Prentice_1989}. This is distinct from our definition of a surrogate variable, which can be thought of as an alternative prognostic variable and is unrelated to any treatment.
\end{rema}

To distinguish different feature types, we introduce the taxonomy in Table \ref{table_taxonomy_surrogate_decoy}. A surrogate is thereby defined relative to a specific target feature. Our algorithm searches a potentially large candidate pool for surrogates of each feature in a given target set. For each target-candidate pair, we assess the surrogate's predictive contribution when replacing the target as well as its correlation with the target. This helps distinguish surrogates from noise and independent predictors. In our simulation studies, we further distinguish surrogate biomarkers from decoys, which have zero coefficient in the generating model. This allows us to introduce an adversarial feature that is correlated with the target (and may therefore replace it), but contributes no additional outcome signal conditional on the other predictors in that model. This is helpful to assess to what extent correlation and predictive signal determine surrogate discovery, respectively. 

\begin{table}[h]
\bigskip
\centering
\renewcommand{\arraystretch}{1.5}
\begin{tabular}{>{\centering\arraybackslash}m{3cm}>{\centering\arraybackslash}m{3cm}>{\centering\arraybackslash}m{3cm}}
\toprule
 & \multicolumn{2}{c}{\textbf{Predictive of response $y$ (non-zero coefficient)}} \\
\cmidrule(l{3pt}r{3pt}){2-3}
\textbf{Correlated with target} & \textbf{Yes} & \textbf{No} \\
\midrule
\textbf{Yes} & Surrogate & Decoy \\
\textbf{No} & Independent predictor & Noise \\
\bottomrule
\end{tabular}
\caption{Feature Taxonomy by Correlation with the Target and
Conditional Association with $y$. The taxonomy is model-based,
i.e., surrogates and decoys are defined in the context of a
multivariate model.}
\label{table_taxonomy_surrogate_decoy}
\end{table}

\section{Methodology}
In order to instantiate our algorithm, we need a prediction model that offers high interpretability, e.g. expresses the prediction as a linear combination of predictors, aligns with our ``bet on sparsity'', and is amenable to feature selection. One such family of models is the Lasso \citep{tibshirani1996regression} and its extensions. For exposition, it is helpful to first consider the general Lasso before we also present its more recent univariate-guided derivative, uniLasso \citep{Chatterjee_2025}.
\subsection{The Lasso and its Feature Selection Properties}
Given a set of predictors and responses $\{(x_i, y_i)\}^{n}_{i=1}$, the Lasso minimizes a least-squares loss with an $\ell_1$ penalty:
\begin{equation}
\hat{\beta} = \argmin_{\beta_0, \beta}\;
\left\{
\frac{1}{2n} \sum_{i=1}^{n}
\Big( y_i - \beta_0 - \sum_{j=1}^{p} x_{ij}\,\beta_j \Big)^2
+ \lambda \sum_{j=1}^{p} \lvert \beta_j \rvert
\right\}, \quad  \lambda \geq 0
\label{eq:lasso}
\end{equation}

This can also be expressed as a budget constraint $t$ on the vector of coefficients, such that $\sum_{j=1}^{p} |\beta_j| = \lVert \beta \rVert_1 \leq t$. To align with the solution of the Lagrangian form, we set $t = \lVert \hat{\beta}_{\lambda} \rVert_1$. The $\ell_1$ constraint provides the Lasso with a number of properties relevant to our work \citep{tibshirani1996regression, knight2000asymptotics, donoho2006most}. First, it encourages a sparse solution and enables feature selection. Sparse here means that the model returns only a few nonzero coefficients. We refer to the set of variables with nonzero coefficients as the active set $\mathcal{A}$, corresponding to the target set $\mathcal{T}$. Second, the $\ell_1$ penalty allows us to fit models in high-dimensional settings, where the number of predictors exceeds the sample size.

Despite these properties, the Lasso suffers from several limitations, including spurious or inconsistent feature selection and the potential to miss variables especially when there is a set of strong, but highly correlated features \citep{zou2005regularization, zhao2006model}. To mitigate the issue in this work, we also include the uniLasso \citep{Chatterjee_2025}, an extension of the Lasso that integrates the signs and magnitudes of univariate coefficients to produce an even sparser active set.

\subsection{The UniLasso as an Alternative to the Lasso}

The uniLasso involves a two-stage procedure, where the response is first regressed on every variable separately and the signs and magnitudes are recorded. In a second step, this univariate signal is then incorporated into the loss function of the Lasso, with an additional non-negativity constraint. \citet{schuessler2025statistical} recently showed that the uniLasso is an attractive base learner for biomarker discovery, including in the search for heterogeneous treatment effects, given its sparsity and potential to reduce the false discovery rate.
\begin{enumerate}
    \item \textbf{Univariate fits.} For each $j = 1, \dots, p$, compute the
    univariate intercepts and slopes $(\hat{\beta}_{0j}, \hat{\beta}_j)$ and their
    leave-one-out (LOO) counterparts $(\hat{\beta}_{0j}^{-i}, \hat{\beta}_j^{-i})$
    \item \textbf{Fit a constrained Lasso.} Fit the Lasso, with an intercept, no
    standardization, and a nonnegativity constraint, in which $y$ is the response and the univariate LOO fits are used as features \smallskip
    \[
   \argmin_{\theta, \theta_0}\;
    \left\{
    \frac{1}{n} \sum_{i=1}^{n}
    \Big( y_i - \theta_0 - \sum_{j=1}^{p}
    \big(\hat{\beta}_{0j}^{-i} + x_{ij}\,\hat{\beta}_j^{-i}\big)\,\theta_j \Big)^2
    + \lambda \sum_{j=1}^{p} \theta_j
    \right\}
    \]
    \[
    \text{subject to } \theta_j \geq 0 \quad \forall\, j > 0.
    \]
    \item \textbf{Assemble final model.} The fitted model is
    \[
    \hat{\eta}(x) = \hat{\gamma}_0 + \sum_{j=1}^{p} \hat{\gamma}_j\, x_j,
    \qquad
    \hat{\gamma}_j = \hat{\beta}_j\,\hat{\theta}_j,
    \qquad
    \hat{\gamma}_0 = \hat{\theta}_0 + \sum_{\ell=1}^{p} \hat{\beta}_{0\ell}\,\hat{\theta}_\ell.
    \]
\end{enumerate}
\subsection{A New Algorithm for Discovering Surrogate Features}

Our surrogate search algorithm (see Algorithm \ref{alg:surrogate_search}) can be summarized in three steps: i) train a reference model with feature selection properties and tune, then fix its hyperparameters; ii) perform an iterative search where one member of the active set gets replaced by a candidate surrogate feature, holding everything else fixed; iii) evaluate the loss under the target-surrogate swap in this post-fitting procedure. 

\begin{figure}[p]
  \centering
  \makebox[\textwidth][c]{\includegraphics[width=1.1\textwidth]{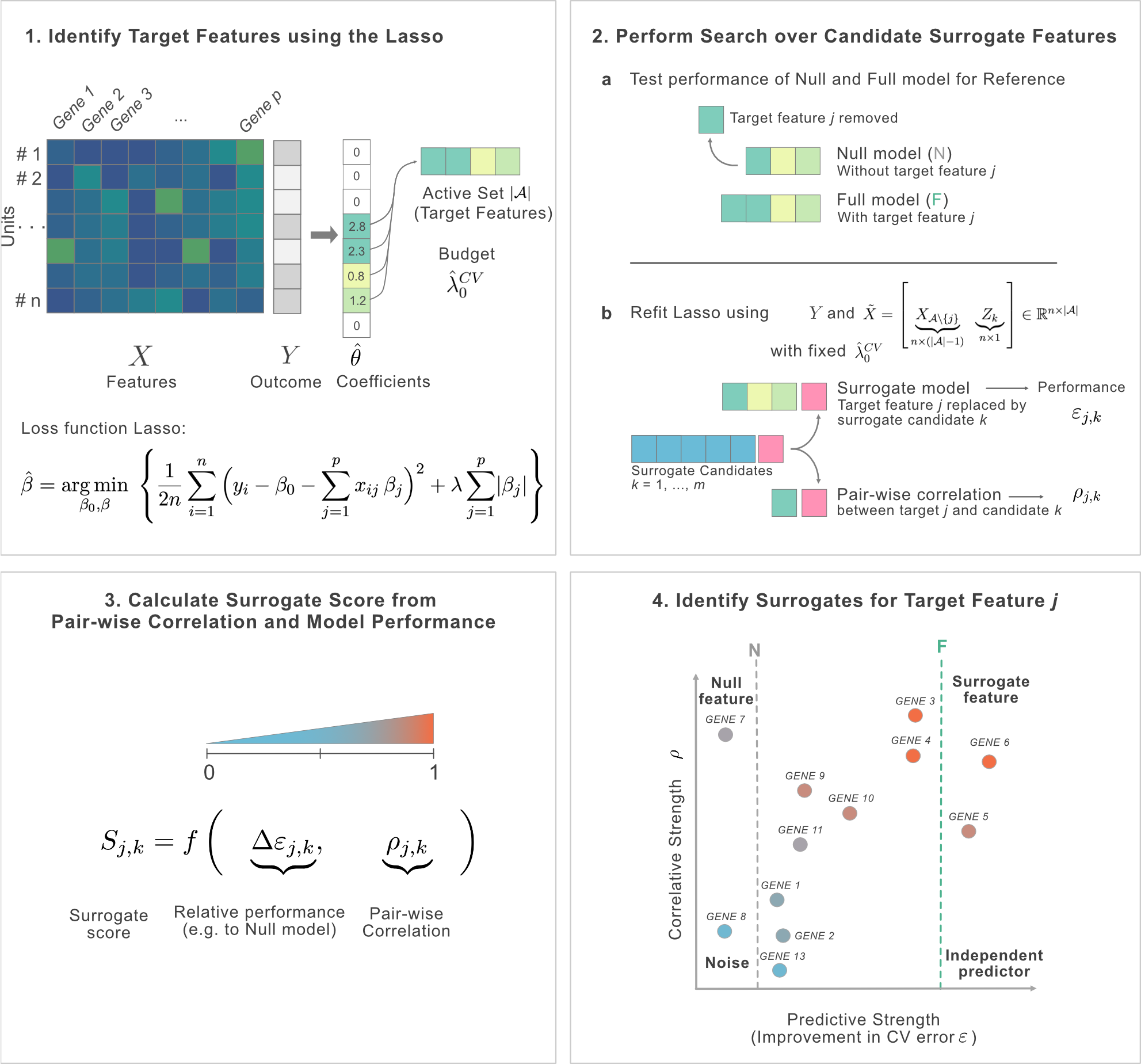}}
  \caption{\textbf{Conceptual Design of Algorithm for Surrogate Biomarker Discovery.} The figure shows the algorithm for identifying surrogate biomarkers in four steps. In the first step (panel 1, top left), the Lasso model is fitted, given an outcome $Y$ and some candidate target features $X$. The target set is then identified from the active set of this model. The model with all members of the active set defines the Full model. This model is then used (panel 2, top right) to iteratively replace each member of the active set (target feature), one-by-one, by a candidate surrogate feature, which yields a surrogate model. Its performance is then evaluated, together with the pair-wise correlation between the target feature and its candidate surrogate feature. Both quantities are then combined into a Surrogate score (panel 3, bottom left). Surrogate features are defined as being highly correlated with their corresponding target feature and yielding performance on par with or superior to the Full model (panel 4, bottom right).}
  \label{fig:illustration_surrogate_search_allgorithm} 
\end{figure}

We begin by fitting a reference model (here the Lasso) using $K$-fold cross-validation (CV) to select the optimal shrinkage factor $\lambda_0$. As we shall see, it proves useful to fix $\lambda_0$ at this value and hold it constant throughout the subsequent phases. The model further provides an intercept $\hat{\theta}_0$ and a coefficient vector $\hat{\theta}$, whose nonzero entries define the active (target) set $\mathcal{A} = \{j : \hat{\theta}_j \neq 0 \}$. In the presence of the full target set, we refer to this model as the ``full model'' (Panel 1 in Figure~\ref{fig:illustration_surrogate_search_allgorithm}).

In a second step, we modify this reference model by considering \textit{one target feature at a time} and exploring all models that lie exactly ``one hop'' away---that is, models in which the target is replaced by a single feature from the candidate set. Removing the target feature yields a model with $\lvert\mathcal{A}\rvert - 1$ features, which we call the ``null model'', and we record its performance. The goal is now to admit one candidate feature at a time and determine whether it can ``take the spot'' of the original target. For each candidate, we refit the model using the fixed penalty $\lambda_0$, allowing the coefficients of the remaining features to be re-estimated in a post-fitting step, and record its performance via $K$-fold cross-validation. Granting the candidate the same budget as the target forces it to exhibit comparable statistical properties. A surrogate that recovers performance improves on the null model and may approach, be on par with, or even outperform the full model (see bottom right panel in Figure~\ref{fig:illustration_surrogate_search_allgorithm}). A good surrogate model should therefore yield a relatively small increase, or even a decrease, in CV error compared to the full model. Finally, we record the association between each target and the surrogate candidate. We repeat this procedure for each target-surrogate candidate pair.

\begin{algorithm}[h!]
\caption{\textbf{: Surrogate Search Algorithm}}
\begin{algorithmic}
\State
\State \textbf{Input: } Data $\mathbf{X} \in \mathbb{R}^{n \times p}$ (contains target features), surrogate data $\mathbf{Z} \in \mathbb{R}^{n \times m}$ (candidate surrogates, possibly $\mathbf{Z} \subseteq \mathbf{X}$), response $\mathbf{y}$, number of cross-validation (CV) folds $K$, grid of tuning parameters $\lambda$.
\State \textbf{Output: } List of surrogate candidates with a surrogate score.\\

\State \textbf{1. Train the Lasso (or uniLasso) Model for Target Set}
\State Tune $\lambda$ using $X$ and $y$ with $K$-fold CV to select
$\lambda_0$. Then fit the Lasso (or uniLasso) model at $\lambda_0$
to obtain the coefficient vector $\hat{\beta}$ and active set
$\mathcal{A}$, which is equivalent to the target feature set
$\mathcal{T} = \mathcal{A}$. Record the cross-validated loss
at $\lambda_0$ as \textbf{full model} performance.
\\

\State \textbf{2. Perform the Surrogate Search}
\smallskip
\For{each target feature $j \in \mathcal{A}$}
 \State \textbf{2.1 Fit the null model.} Remove $j$ from the active set and refit the Lasso (or uniLasso) model with fixed $\lambda_0$ using $X_{\mathcal{A} \setminus \{j\}}$, recording the CV loss (or other metric).
\State \textbf{2.2 Search over candidate surrogates.}
\For{each candidate surrogate feature $k \in \mathcal{Z}$}
\State Add the candidate surrogate $Z_k$ to the reduced active set to form the design matrix
\begin{equation*}
\tilde{X}
= \left[\, X_{\mathcal{A} \setminus \{j\}} \;\; Z_k \,\right]
\in \mathbb{R}^{n \times |\mathcal{A}|}.
\end{equation*}
\State \textbf{a. Measure surrogate model performance.}
Refit the Lasso (or uniLasso) with fixed $\lambda_0$ using
$\tilde{X}$ and $y$, recording the CV loss.
\State \textbf{b. Compute the correlation.}
Compute the pairwise correlation $\rho_{j,k}$ between target
feature $j$ and candidate surrogate $k$.
\EndFor
\EndFor
\\

\State \textbf{3. Evaluate the Surrogate Candidates}
\State Compute the final surrogate score
\begin{equation*}
S_{j,k} = f\left(\Delta\varepsilon_{j,k}, \rho_{j,k}\right).{}^{\dagger}
\end{equation*}

\State Rank the candidate surrogates by CV loss relative to the null
and full model losses and by their pairwise correlation for each
target feature.
\\

\State \textbf{Return:} The list of surrogate candidates, ranked
by their surrogate score $S_{j,k}$.
\end{algorithmic}
\label{alg:surrogate_search}

\par\smallskip
\end{algorithm}
\begingroup
\footnotesize
\noindent\textsuperscript{\(\dagger\)}\,In the simplest form, one may
take an equally weighted average of both metrics. In the application
shown in Figures~\ref{fig:surrogate_search_metabric_unilasso}
and~\ref{fig:surrogate_search_metabric_lasso}, we use
$S_{j,k} = \frac{1}{2}
\left(\widehat{\Delta\varepsilon}_{j,k} + |\rho_{j,k}|\right)$,
where $\widehat{\Delta\varepsilon}_{j,k}$ denotes the
min--max-scaled CV performance improvement.\par
\endgroup \newpage

\begin{rema}
    Although we focus on the performance interval between the null and full model, surrogates from a new feature set $Z$ may \emph{outperform} their targets. Conversely, a \textit{harmful} feature (performance below null model), may indicate multicollinearity or variability.
\end{rema}

\subsection{Pre-selection of Surrogate Candidates using the KKT Conditions}

In settings with many covariates, one can easily see that iterating over each potential surrogate for every member of the active set can become computationally intractable. This becomes even more acute when trying to identify a combination of surrogates for a given target feature. To limit our list of potential surrogate candidates, we introduce a pre-selection step. Specifically, we turn to a gradient-based screening rule that is based on the Karush-Kuhn-Tucker (KKT) conditions, which are necessary optimality conditions for the Lasso. We use this as a heuristic to subset our surrogate candidate pool for all target features. For other pre-screening procedures, including the strong rule, we refer to \citep{Tibshirani_2011}. These conditions state that the solution to the Lasso from equation \ref{eq:lasso} needs to satisfy the following stationarity condition \citep{hastie2015statistical}:
\begin{equation}
\underbrace{\frac{1}{n}\,x_j^\top\!\left(y - \hat{y}\right)}_{\displaystyle g_j}  = \lambda s_j ,
\qquad j = 1, \dots, p,
\label{equ:stationarity}
\end{equation}
where $s_j$ is the subgradient of the absolute value function, defined as 
\begin{equation*}
s_j =
\begin{cases}
\operatorname{sign}(\beta_j) & \text{if } \beta_j \neq 0, \\[4pt]
[-1,\,1] & \text{if } \beta_j = 0.
\end{cases}
\end{equation*}

The optimality condition says the gradient $g_j$, which is the dot product of the residual with feature $x_j$ must be equal to $\lambda s_j$, meaning that for any optimal $\lambda^*$, the gradient of any feature needs to satisfy $\lvert g_j \rvert = \lambda^*$ in the active set and $\lvert g_j \rvert \leq \lambda^*$ to be inactive \citep{hastie2015statistical}. Consequently, any feature with $\lvert g_j \rvert$ just below $\lambda$ was on the verge of entering the active set and is thus a relevant contender in our surrogate search. By focusing on these top $c$ contenders or within a certain tolerance level in the inactive set, we are now able to prioritize our surrogate search and develop a screening criterion that narrows down our search to a much smaller set of variables.

\begin{algorithm}[H]
\caption{\textbf{: KKT-Based Surrogate Screening} (Gaussian case)}
\begin{algorithmic}
\State
\State \textbf{Input: } Data $X \in \mathbb{R}^{n \times p}$, response $y$, target feature $t$, active set $\mathcal{A}$, penalty $\lambda_0$, tolerance $\varepsilon$, max number of surrogates $c$
\State \textbf{Output: } Surrogate candidate set $\mathcal{C}$ with scores $g_j$.
\State

\State \textbf{1. Fit the  Lasso:} Using cross-validation and $X, y$ fit the Lasso and extract coefficients $\hat{\beta}$ at $\lambda_0$

\State \textbf{2. Compute the residuals:} Obtain the predictions from the linear model $\hat{y} = X\hat{\beta}$ to form residuals $r = y - \hat{y}$

\State \textbf{3. Compute KKT-based gradient:} For each candidate $j \notin \mathcal{A}$, compute
\[
g_j = \frac{1}{n}\,\big| {x_j}^\top r \big|
\]

\State \textbf{4. Select candidate surrogates:} Rank all surrogates and subset the candidate set to
\[
\mathcal{C}^* =
\begin{cases}
\{\, j : |\,g_j - \lambda_0\,| < \varepsilon \,\} & \text{if } c = \varnothing \\[4pt]
\text{top-}c \text{ features by } g_j & \text{otherwise.}
\end{cases}
\]

\State \Return $\mathcal{C}^*$ and scores $\{g_j\}$.
\end{algorithmic}
\label{alg:KKT}
\end{algorithm} 

\section{Conditional Post-Selection Inference for Surrogate Discovery}

In many disciplines, we wish to quantify the uncertainty associated with surrogate candidates identified through a data-dependent search. This requires accounting for the fact that our surrogate search is dependent on the selection of the target set. To better understand to what extent a surrogate candidate is a hit, we therefore need to construct a testing procedure (and confidence intervals) that allows us to quantify the uncertainty associated with this finding. To develop such a procedure based on predictive performance, we need to understand the distribution of the difference in CV error between the full model (or null model) and the surrogate model. Algorithm~\ref{alg:surrogate_search} uses cross-validated error as a metric for ranking and identifying potential surrogate features. However, obtaining a clearly defined reference distribution for the difference between the surrogate and the reference model turns out to be challenging. Even if this distribution can be made tractable, one needs to account for the data-dependent selection of target features (active set) in the first step of our procedure. This is because consistency in variable selection and signs generally does not hold---and there are several seminal papers that have assessed the variability or lack of consistency of the Lasso \citep{10.1111/rssb.12265, Chatterjee_2025, Tibshirani_2013, zhao2006model}. The need for a selective inference approach is further motivated by the KKT-based filtering criterion, which, when applied to narrow down the candidate pool, introduces an additional data-dependent selection step for surrogate candidates, even if the Lasso correctly recovers the true underlying support and coefficient signs.

Given the variability in target selection, any inference procedure, therefore, needs to account for this conditional selection. In this context, \citet{Lei_2018} offer a potential solution, but sample splitting may incur a loss of precision when only a fraction of the observations is reserved for inference.
For example, for $\pi=0.5$, a 50/50 selection--inference split
incurs an approximate standard-error inflation factor of
$\frac{1}{\sqrt{1-\pi}}=\sqrt{2}$ relative to full-sample
inference. Since larger $\pi$ may improve variable selection
but leave fewer observations for inference, the choice of
$\pi$ entails a trade-off between selection quality and precision in the selection inference.

\subsection{The Surrogate Coefficient as an Inferential Target}

As an alternative, one may therefore consider an inference procedure that shifts the focus of our selective inference from predictive performance to another type of test, while still providing evidence relevant to surrogate discovery. It turns out that when looking at the coefficients as an inferential target, our selective inference problem becomes much more tractable. In this work, we therefore focus on constructing selection-adjusted confidence intervals for the surrogate candidate’s coefficient in the replacement model. These intervals complement the predictive performance comparison: they quantify uncertainty in the coefficient, rather than in the cross-validated performance recovered by the candidate.

In addition to facilitating the derivation of a tractable reference distribution, focusing on surrogate coefficients as inferential target rather than predictive performance may have an additional advantage. For models with a large active set, dropping a single target feature may produce only a minimal change in predictive performance, potentially limiting the power to detect performance recovery from a surrogate candidate. By focusing on the coefficient in a given model, we aim to mitigate this concern.

Our selective inference approach draws on the polyhedral lemma, as described in \citet{Lee_2016}. As before, let $\mathcal{A}$ denote the active set selected by the Lasso and $\mathcal{C}$ the set of surrogate candidates, which may stem from inactive features or an additional set of features from a design matrix $Z$. For each target feature $j \in \mathcal{A}$ and candidate $k \in \mathcal{C}$, we now want to place some uncertainty estimate on the coefficient of surrogate $k$ for replacing target feature $j$. The replacement/surrogate model then has feature set $ F_{j,k} = (\mathcal{A} \setminus \{j\}) \cup \{k\}.$ We further let $\beta_k^{F_{j,k}}$ denote the coefficient of the surrogate candidate
feature $x_k$ in the model with feature set $F_{j,k}$, adjusting for the remaining active features in $\mathcal{A} \setminus \{j\}$. We now wish to test the hypothesis that this coefficient is zero, and construct a confidence interval for it at a specified nominal coverage level.
\begin{equation}
    H_0: \beta_k^{F_{j,k}} = 0,
\end{equation}

To proceed with selective inference, we first recognize that the surrogate candidate's coefficient estimate in the Gaussian least-squares replacement model can be expressed as a linear contrast, that is, a weighted sum of the observed outcomes. Invoking the polyhedral lemma  using the constraints of \citet{Lee_2016} for the active set and signs as well as any constraints that arise from the KKT-based filter we are then able to derive its conditional distribution under the appropriate selection constraints. Algorithm \ref{alg:selective_inference} describes the procedure to perform the selective inference. It should be noted that, prior to selection, we introduce
an additional randomization step by splitting the data or
injecting additional noise. By performing selection only on a fraction $\pi$ of the data, data carving allows us to retain some information from this selection fraction for inference, which we would lose when using data splitting or fission  \citep{fithian2014optimal}. As shown in Algorithm~\ref{alg:selective_inference}, we can calculate the coefficient using the contrast vector $a_{j,k}$ as $\beta_k^{F_{j,k}} = a_{j,k}^{\top}\mu$, where $\mu$ is the true mean response vector. This quantity can be estimated using $\widehat{\beta}_k^{F_{j,k}} = a_{j,k}^{\top}y$. This is also the coefficient for which we evaluate the empirical coverage of the confidence intervals in the selective inference experiments in the remainder of our study.

\subsection{Conditional Inference based on the Polyhedral Lemma}

In a nutshell, our approach first identifies a polyhedron containing all noisy outcome vectors that would lead to the same Lasso selection and candidate-screening decisions. We then hold fixed the part of the noisy outcome that remains after removing the component explained by the contrast direction. This allows us to remove dependence on the remaining unknown mean components and to isolate inference for the surrogate candidate's coefficient. Each selection constraint then becomes a linear inequality in the noisy coefficient estimate. Together, these inequalities define an interval of admissible values. The coefficient estimate based on the original outcome and its noisy counterpart jointly follow a bivariate normal distribution \citep{Taylor_lassoinf, liu2023exact}. In contrast to the hard truncation in \citet{Lee_2016}, restricting the noisy estimate to the selection interval imposes a smooth selection weight on the original estimate \citep{liu2023exact, Tian_2018, Fry_2025}. This gives a selection-adjusted distribution for the original coefficient estimate. By inverting its CDF, we obtain a confidence interval for the surrogate candidate's replacement-model coefficient. To test the sensitivity of our selective inference approach, we test three configurations plus a naive approach, as detailed in Table \ref{table_selective_inference_comparison}. While the randomization schemes differ only slightly across methods (technically speaking, data fission and splitting involve some form of randomization), both data carving and naive inference can be performed without randomization. Because data carving conditions on a function of the data rather than the full data, it can, in theory, retain more information for inference after selection than data splitting, potentially yielding higher precision in some settings.

\begin{table}[h]
\footnotesize
\bigskip
\centering
\renewcommand{\arraystretch}{1.5}
\begin{tabular}{
  >{\centering\arraybackslash}m{2.5cm}
  >{\centering\arraybackslash}m{3cm}
  >{\centering\arraybackslash}m{3.5cm}
  >{\centering\arraybackslash}m{3cm}
}
\toprule
\textbf{Method}
  & \textbf{Randomization scheme}
  & \textbf{Distribution for inference}
  & \textbf{Reference} \\
\midrule
Data Fission  / Data Splitting
  & $y+\varepsilon$ or subset of units (e.g.\ 80\%)
  & Conditional on data used for selection
  & \cite{Fry_2025,Leiner_2023,Tian_2018,fithian2014optimal} \\
Data Carving
  & Same
  & Conditional on active set and signs of the randomized data
  & \cite{fithian2014optimal} \\
Naive
  & Same
  & Unadjusted distribution -- selection ignored.
  & --- \\
\bottomrule
\end{tabular}
\caption{Comparison of selective inference methods}
\label{table_selective_inference_comparison}
\end{table}
\begin{algorithm}[p]
\caption{\textbf{Selective Inference for Surrogate Feature Models}
(Gaussian Case)}
\label{alg:selective_inference}
\begin{algorithmic}

\State \textbf{Input:} Feature matrix $X$, additional candidate
matrix $Z$ if applicable, response $y$, fixed penalty $\lambda_0$,
known noise variance $\sigma^2$, selection fraction $\pi\in(0,1]$ and $\alpha$ level.
\State \textbf{Output:} Coefficients, confidence
intervals, and  $p$-values for target--candidate pairs.\smallskip
\State \textbf{1. Fit the Randomized Lasso}
\State Set $\gamma=(1-\pi)/\pi$, generate independent noise
$\omega\sim N(0,\gamma\sigma^2I_n)$, and set $\tilde y=y+\omega$.
Fit the Lasso at $\lambda_0$ using $X$ and $\tilde y$.
Record the active set $\mathcal A$, coefficient signs, and candidate
set $\mathcal C$. Represent the selection event by the
polyhedral constraints $H\widetilde Y\leq h$.\smallskip
\For{each target $j\in\mathcal A$ and candidate $k\in\mathcal C$}
    \State \textbf{2. Construct the replacement design and contrast.}
    Set $F=F_{j,k}=(\mathcal A\setminus\{j\})\cup\{k\}$ and compute
    \[
        \widetilde X_{j,k}
        =[\,X_{\mathcal A\setminus\{j\}}\;\;Z_k\,],
        \qquad
        a_{j,k}
        =
        \widetilde X_{j,k}
        (\widetilde X_{j,k}^{\top}\widetilde X_{j,k})^{-1}
        e_{k,F}.
    \]
    Use $X_k$ instead of $Z_k$ for inactive candidates from $X$.
    The Gram matrix is assumed invertible, and $e_{k,F}$ selects
    the candidate's coordinate within $F$.
    \smallskip
    
    \State \textbf{3. Compute the coefficient, variance, and
    projection residual.}
    \[
        t_{\mathrm{obs}}=a_{j,k}^{\top}y,
        \qquad
        \tau^2=\sigma^2a_{j,k}^{\top}a_{j,k},
        \qquad
        \tilde r_{\mathrm{obs}}
        =\tilde y-\frac{a_{j,k}}{a_{j,k}^{\top}a_{j,k}}\,
                    a_{j,k}^{\top}\tilde y.
    \]
    Here, $t_{\mathrm{obs}}$ is the candidate's least-squares
    coefficient estimate,
    $\tau^2$ its pre-selection variance, and
    $\tilde r_{\mathrm{obs}}$ the noisy outcome component
    perpendicular to the contrast.
    \smallskip

    \State \textbf{4. Determine the selection interval.}
    Condition on $\widetilde R=\tilde r_{\mathrm{obs}}$.
    Set $u=Ha_{j,k}/(a_{j,k}^{\top}a_{j,k})$ and
    $v=h-H\tilde r_{\mathrm{obs}}$, and compute
    \[
        L=\max_{i:u_i<0}\frac{v_i}{u_i},
        \qquad
        U=\min_{i:u_i>0}\frac{v_i}{u_i}.
    \]
    Empty index sets give $L=-\infty$ or $U=\infty$;
    constraints with $u_i=0$ require $v_i\geq0$.
    These limits restrict the noisy contrast
    $B=a_{j,k}^{\top}\widetilde Y$.
    \bigskip

    \State \textbf{5.1 Construct the selective confidence interval.}
    Let $T=a_{j,k}^{\top}Y$ and
    $\theta=\beta_k^{F_{j,k}}=a_{j,k}^{\top}\mu$.
    Before imposing the selection interval, and conditional on
    the perpendicular component,
    \[
        \begin{pmatrix}T\\B\end{pmatrix}
        \sim N_2\!\left(
            \begin{pmatrix}\theta\\\theta\end{pmatrix},
            \tau^2
            \begin{pmatrix}
                1 & 1\\
                1 & 1+\gamma
            \end{pmatrix}
        \right).
    \]
    Evaluate the selective CDF using bivariate normal probabilities:
    \[
        G_\theta(t)
        =
        \frac{\Pr_\theta(T\leq t,\ L\leq B\leq U)}
             {\Pr_\theta(L\leq B\leq U)},
    \]
    where probabilities condition on
    $\widetilde R=\tilde r_{\mathrm{obs}}$.
    Numerically solve
    \[
        G_{\theta_{\mathrm{lower}}}(t_{\mathrm{obs}})
            =1-\alpha/2,
        \qquad
        G_{\theta_{\mathrm{upper}}}(t_{\mathrm{obs}})
            =\alpha/2.
    \]

    \State \textbf{5.2 Compute the $p$-value.}
    For $H_0:\beta_k^{F_{j,k}}=0$, compute
    \[
        p_{j,k}
        =2\min\{G_0(t_{\mathrm{obs}}),1-G_0(t_{\mathrm{obs}})\}.
    \]

\EndFor
\smallskip

\State \textbf{Return:} The coefficient estimates, confidence intervals, and $p$-values for each target--candidate pair.

\end{algorithmic}
\end{algorithm}

\begin{rema}
    In step 4 of Algorithm \ref{alg:selective_inference} we use a randomized version of $\tilde{y}$ instead of $y$, where the randomization can be the result of sample splitting or injecting some noise $\omega$. This step replaces hard bounds on the distribution with smooth limits and allows us to use the bivariate normal instead of the truncated normal distribution with $T=a_{j,k}^{\top}Y$; the latter's CDF is parameterized by $\operatorname{TN}(\theta,\tau^2;L,U)$, as described in \citet{Lee_2016}. For a derivation and additional background on the intuition behind this form of randomization or data carving, we refer to \citet{Fry_2025, Panigrahi_2024, Tian_2018} and \citet{liu2023exact}. Turning to the bivariate normal distribution has several advantages here, namely it is computationally more tractable and may yield shorter confidence intervals and greater power. Without randomization the confidence intervals have infinite expected length \citep{Kivaranovic_2024}.
\end{rema}

\begin{rema}
We account for selection of the active set and coefficient signs, but not for the cross-validated choice of $\lambda$. Our selective-inference procedure treats $\lambda$ as fixed and does not account for its selection by $K$-fold cross-validation on the same data. This is the approach taken in prior empirical work. Our simulations suggest that using cross-validation to select $\lambda$ before applying the approach in \citet{Lee_2016} yields approximately nominal coverage. One may overcome limitations from this approach by selecting $\lambda$ on an independent tuning set of the data.
\end{rema}

\begin{rema}
We use the unpenalized ordinary least-squares coefficient
in Algorithm ~\ref{alg:selective_inference} for several reasons. First, because we consider each surrogate candidate (or pair) separately, we do not need to select a sparse subset from the full candidate pool, provided the replacement model is identifiable. Second, the unpenalized approach may allow for more sensitive screening, as some surrogate coefficients may be shrunk to zero in the penalized model. When all replacement-model coefficients remain nonzero and their sign vector $s$ is fixed, the penalized estimate (though not the corresponding confidence intervals) can also be obtained through the additive correction $\hat b_{\mathrm{Lasso}} = \hat b_{\mathrm{OLS}} - n\lambda_0 (\widetilde X^\top\widetilde X)^{-1}s$, where $n$ is the sample size, $\lambda_0$ is the fixed penalty during the replacement fitting, and $\widetilde X$ is the replacement design matrix.
\end{rema}

\section{Surrogate Search in Numerical Simulations} 

In a first step, we hypothesized that several properties of a surrogate feature may influence its suitability as a replacement for a target feature. Chief among them are its correlation with the corresponding target and its predictive strength (i.e., the true magnitude of its coefficient in predicting $y$). To stress-test our algorithm, we introduce two adversarial contenders for the target's spot: a \textit{decoy}, defined as a variable correlated with the target feature but with a zero coefficient; and independent predictors, defined as variables that are predictive of $y$ but bear no correlation with the target. By varying the surrogate’s correlation with its target and its predictive strength, we control how competitive these adversarial features are in comparison to our surrogate. Finally, as we lower the signal-to-noise ratio, noise features may equally compete for the surrogate spot in the model.  Our central question in this simulation is then whether the algorithm can identify the true surrogate feature in their presence. To this end, we design a feature matrix in which each target feature is paired with a corresponding surrogate, a decoy, several independent predictors, and a set of noise variables. By constructing many such target features, we can measure how often the algorithm selects the true surrogate feature. We note that the selection of a surrogate is contingent on the selection of the target in the first stage. The empirical simulation, therefore, serves to show how often different types of features are selected, given their targets were selected. 

\subsection{Simulation Setting}
To begin, we generate a scaffold design matrix $X \in \mathbb{R}^{n \times p}$,
where each column follows a standard normal, $x_j \sim \mathcal{N}(0, I_n)$. We
partition its columns into targets, surrogates, decoys, independent predictors,
and noise features, s.t. $$X = [\,X_{target},\; X_{surrogate},\; X_{decoy},\;
X_{independent},\; X_{noise}\,].$$  While we leave the target columns $X_{\text{target}}$ untouched, we construct each surrogate feature by introducing a
controlled correlation $\rho_{surrogate}$ with its corresponding target. Standardizing the target feature $\tilde{x}_{target,j}$ and an independent draw
$\tilde{b}_j$ (both centered and scaled), we set 
$x_{surrogate,j} = \rho_{surrogate}\,\tilde{x}_{target,j} + \sqrt{1 - \rho_{surrogate}^{2}}\;\tilde{b}_j$, 
so that $\mathrm{corr}(x_{surrogate,j},\, x_{t,j}) = \rho_{surrogate}$ for each surrogate--target pair $j$, where $\tilde{x}_{target,j}$ is the standardized target feature and $\tilde{b}_j$ an independent standardized innovation. Next, we construct the decoys by the same logic, but with a fixed correlation $\rho_{decoy}$ and no coefficient in the outcome model. Finally, independent predictors carry a nonzero coefficient $\beta_{independent}$, but are not correlated to their corresponding target. The response vector is then formed by summing all variables with nonzero
coefficients, with noise injected to achieve a target signal-to-noise ratio (SNR).
\begin{equation}
y = X_{target}\,\beta_{target}
+ X_{surrogate}\,\beta_{surrogate}
+ X_{independent}\,\beta_{independent}
+ \epsilon,
\end{equation}

We stress-test the algorithm across four settings, each varying a single axis
while holding the remaining ones fixed. The baseline configuration is
$n = 500$, $p = 200$, $n_{\text{target}} = 10$, one surrogate and one decoy per
target, correlations with each target of $\rho_{s} =\rho_{d} = 0.5$, and coefficient strength $\beta_{t} = 1$, $\beta_{s} = 0.05$, $\beta_{i} = 0.2$, and $\text{SNR} = 2$. In \textit{Setting a}, we vary the surrogate–target correlation $\rho_{s}$. In \textit{Setting b}, we vary the surrogate strength $\beta_{s}$ relative to $\beta_{t}$, between 0 and 0.1, where 0.1 indicates a surrogate coefficient magnitude equal to 10\% of its corresponding target coefficient magnitude. In \textit{Setting c}, we test different signal-to-noise ratios (SNRs). Finally, in \textit{Setting d}, we investigate different feature dimensions, including high-dimensional settings with $p >n$. For each selected target, the candidate with the lowest mean CV error was selected as the winning surrogate, provided that it outperformed the null model. For each feature type (surrogate, decoy, or noise), we calculated the selection rate. Since the selection of all targets, as defined in the data-generating model, is not guaranteed, we calculated these rates conditional on the selection of the corresponding target. We refer to the surrogate selection rate, our primary quantity of interest, as the true positive rate (TPR), defined as the proportion of correctly selected true targets for which the corresponding surrogate was identified as the top-ranked surrogate candidate. The variation in the target selection motivates the selective inference approach discussed in the remainder of this study. 

\subsection{Sensitivity to Correlation, Signal, and Dimension}
\begin{figure}[p]
  \centering
  \makebox[\textwidth][c]{\includegraphics[width=0.9\textwidth]{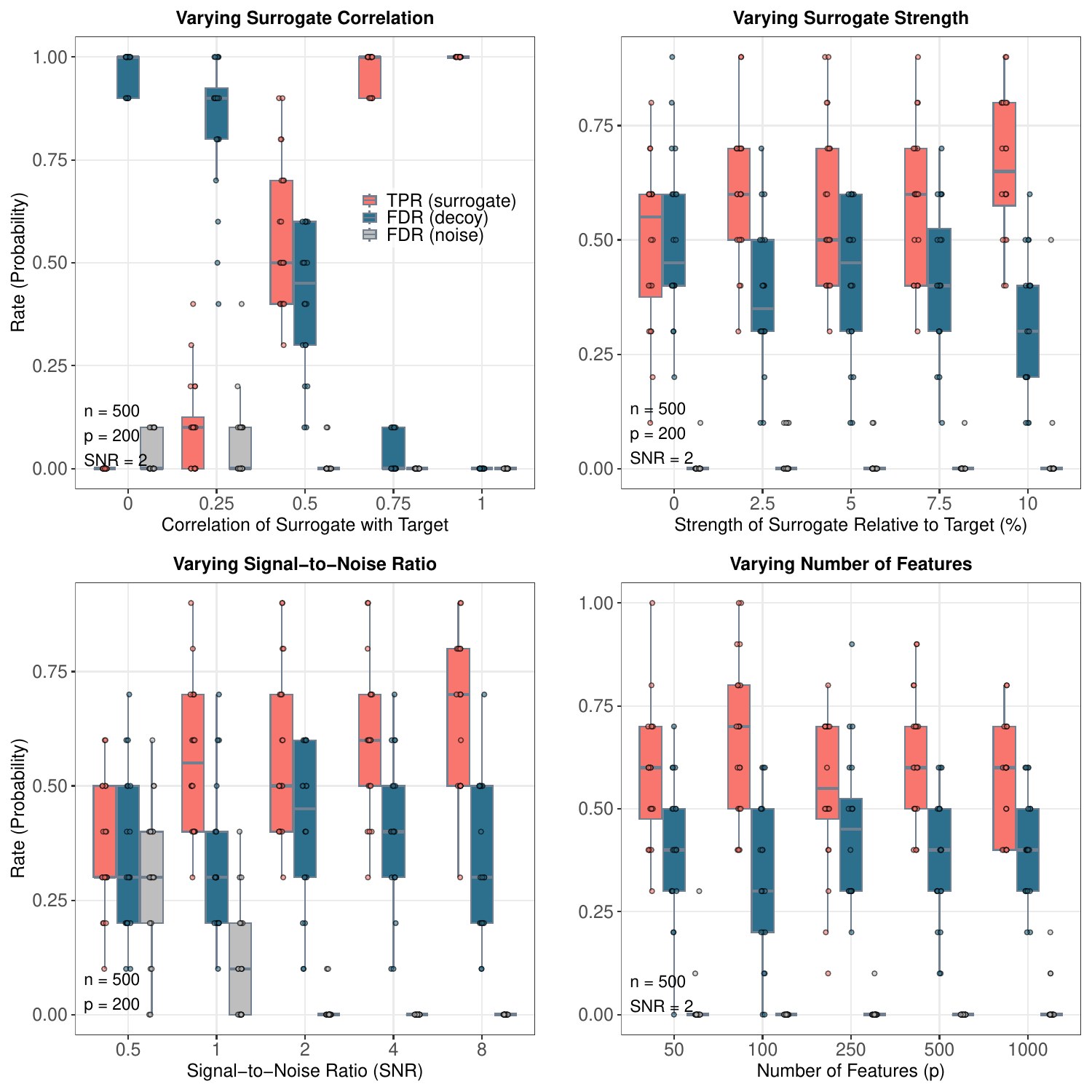}}
  \caption{\textbf{Numeric Simulation of Surrogate Feature Discovery using the Lasso.} The figure shows the true positive rate (TPR) and false discovery rate (FDR) when varying the target-surrogate correlation, the predictive strength of the surrogate, the SNR, and the number of features. Each experiment is repeated 20 times on a sample size of n = 500 and with a constant correlation between targets and decoys of $\rho_d = 0.5$ and a coefficient magnitude for the independent predictors of 0.2, which is lower than that of the target feature ($\beta_{target, j} = 1)$. Note that in the experiment with varying surrogate strength (top right panel), $\beta_s=0$ and equal target correlations result in a setting in which surrogate and decoy are exchangeable under the data-generating model. We retain these labels for consistency although the surrogate selection frequency does not represent a TPR in this specific case.}
\label{fig:surrogate_search_simulation_lasso} 
\end{figure}

Our results in Figures \ref{fig:surrogate_search_simulation_lasso} (Lasso) and \ref{fig:surrogate_search_simulation_unilasso} (uniLasso) show that surrogate performance depends both on the correlation of the surrogate with its target (\textit{Setting a}) and on its magnitude in predicting $y$ (\textit{Setting b}). Except for settings with low signal ($\text{SNR} \leq 1$; \textit{Setting c}), the algorithm consistently chooses either the decoys or the true surrogates over noise variables. Moreover, a relative surrogate coefficient size of $0.025$ (relative to its target) is sufficient to lead to markedly more discovery by our algorithm (\textit{Setting b}), with further gains as the coefficient size increases to 10\%. However, this signal was unable to offset the strong correlation advantage of the decoy when the surrogate had a correlation of $0.25$ and the decoy was fixed at $0.5$ (\textit{Setting a}). Finally, the algorithm remained consistent in its ability to identify the true surrogate feature even as the number of dimensions exceeded the sample size (\textit{Setting d}).

\subsection{Selective Inference}
\begin{figure}[p]
  \centering
  \makebox[\textwidth][c]{\includegraphics[width=0.9\textwidth]{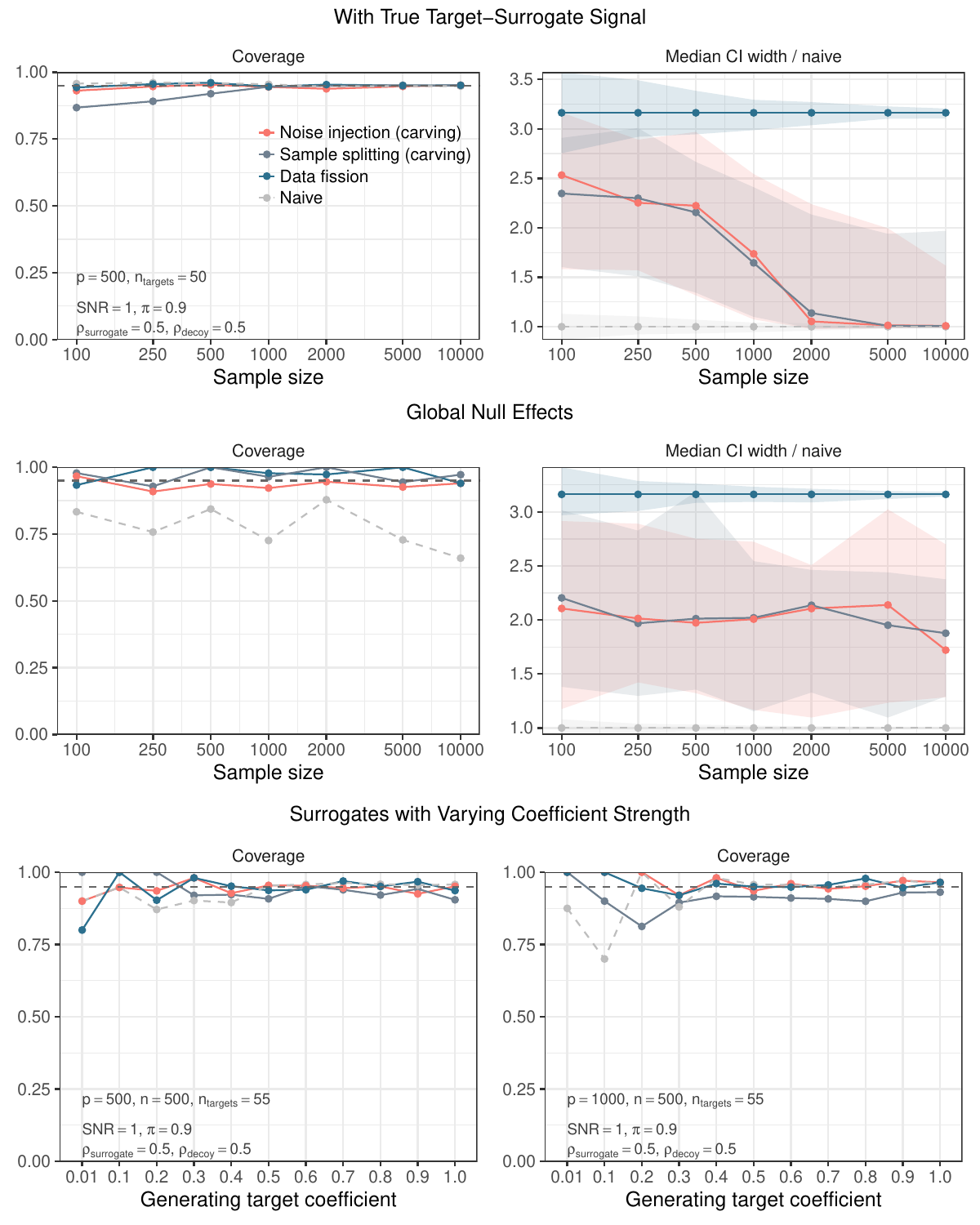}}
  \caption{\textbf{Selective Inference using Randomization, Data Fission, and Data Carving.} Three simulation settings are shown. In the top panel, the sample size is varied and the generating coefficients of the surrogate features are set to 10\% of those of their target features. In the middle panel, the sample size is varied and all coefficients are set to 0 to assess coverage under the global null.  In the bottom panel, the sample size is fixed and each simulation run contains targets with varying coefficient strengths. In the first two settings, empirical coverage is calculated by averaging indicators of whether the true surrogate coefficients in the selected replacement models fall within their CIs across selected predefined targets, followed by averaging across simulation replications. Similarly, CI widths are summarized by calculating the median width across surrogates of selected predefined targets within each replication, followed by the median across replications. In the bottom setting, coverage is calculated by pooling evaluated intervals across replications within each coefficient strength.} 
\label{fig:selective_inference_simulations_compiled} 
\end{figure}

Finally, we tested our selective inference approach (see Figure \ref{fig:selective_inference_simulations_compiled}) in settings with true underlying target–surrogate signal under varying sample size (top),  global null effects (middle), and with varying coefficient strength (bottom). We used the same simulation approach as before, fixing $SNR =1$, $\pi = 0.9$ (fraction for data fission), and $\rho_{surrogate} = \rho_{decoy} = 0.5$, while varying the sample size, number of covariates, and surrogate strength.

After identifying a target set using the Lasso, predefined surrogates from a new set of features were evaluated for the selected targets. Coverage rates in the first two settings were calculated by assessing coverage for each selected target and then averaging the coverage fractions across replications. For the experiment with varying surrogate strength, each run contained targets with different coefficient strengths. Coverage rates were then calculated across simulation replications for each coefficient strength. Coverage was determined by assessing whether the recalculated surrogate/decoy coefficient fell into the given confidence interval. The median of the replication-level median confidence interval widths is shown together with their 2.5-th and 97.5-th percentiles. The results show that, in settings with true signal (top panel), all approaches achieve nominal coverage, particularly as the sample size increases. Confidence intervals based on selective inference are initially wider than naive confidence intervals but narrow as the sample size increases, approaching the width of the naive intervals. In settings with no signal (middle panel) or weak signal (bottom panel), the naive approach is prone to undercoverage. Among the selective inference approaches, noise injection and sample splitting (data carving) yield narrower confidence intervals than data fission. For $\pi = 0.9$, the width of the CIs is, as expected, a factor of $\sqrt{10}$ wider for data fission.

\section{Surrogate Biomarker Search for Breast Cancer Subtypes} \label{sec:app_breast_cancer}

Breast cancer exemplifies an area of precision oncology, where biomarker discovery and biomarker-guided treatment have considerably improved patient outcomes \citep{doi:10.1200/JCO.2008.18.1370, Swain_2022}. This is reflected in clinical guidelines, which specify distinct treatment algorithms for subtypes defined by estrogen receptor, progesterone receptor, and human epidermal growth factor receptor 2 (HER2) status. We apply our method to breast cancer subtype prediction to identify potential surrogate biomarkers, using the METABRIC dataset \citep{curtis_2012, Rueda_2019}. This dataset  contains approx. 2,000 clinically annotated breast cancer samples collected from tumor banks in the UK and Canada, with multiple data modalities, including RNA expression data, copy number alteration (CNA) profiles derived from whole-genome profiling (arrays), clinical outcomes (e.g. time to recurrence), and histopathology labels. 

Specifically, we consider HER2-positive, Luminal B (estrogen receptor [ER]-positive), and triple-negative breast cancer (TNBC). We hypothesized that, because DNA-level alterations can be reflected in gene expression patterns, our algorithm could  identify CNAs, including gene amplifications and deletions, as surrogates for gene expression features associated with breast cancer subtypes. Recently, \citet{Houlahan_2025} developed molecular signatures for breast cancer subtypes, including HER2-positive, ER+ high-risk, and triple-negative (TNBC), from DNA-based features alone, achieving prognostic stratification on par with previously established classifiers that rely on RNA expression \citep{curtis_2012, Rueda_2019}. This suggests that DNA-based features can serve as effective surrogates for RNA-defined subtype signatures, providing an opportunity to study these surrogate features and assess the concordance of our surrogate search findings with the results reported by \citet{Houlahan_2025}.

Our application proceeds in two stages. First, we apply the Lasso to RNA expression data, using these breast cancer subtypes as labels, to identify a target set of predictor genes for each subtype. Because these subtypes have well-characterized gene expression profiles, we can assess the biological plausibility of our initial target set by examining whether it includes genes previously associated with these subtypes \citep{doi:10.1200/JCO.2008.18.1370}. Second, we apply our surrogate search algorithm to identify surrogates for these target features from a pool of DNA-level features defined by CNAs \citep{Houlahan_2025}. From a statistical perspective, this application provides a rich setting for illustrating and testing our method because it spans multiple data modalities, involves high-dimensional settings ($p>n$) for both target selection and surrogate search and motivates sparse models that are able to identify a small, interpretable set of biologically plausible surrogates. 

\begin{figure}[H]
  \centering
  \makebox[\textwidth][c]{\includegraphics[width=1.1\textwidth]{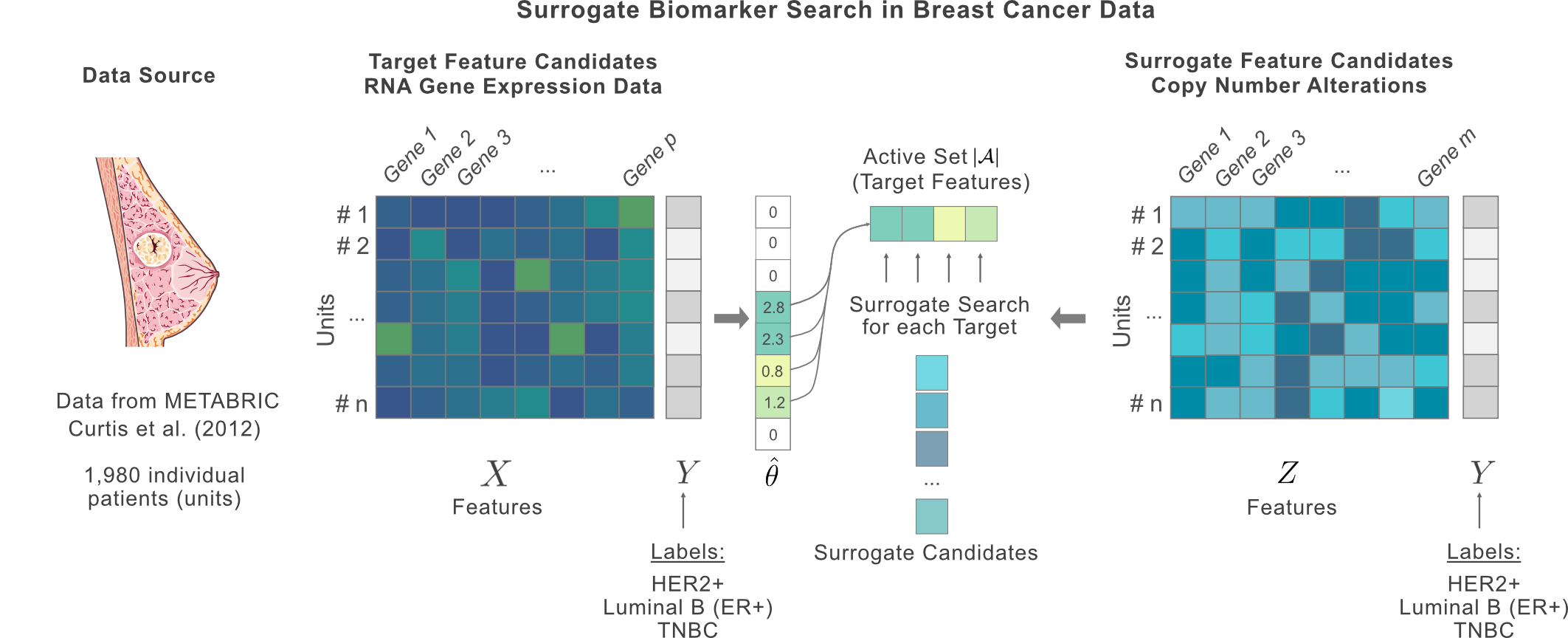}}
  \caption{\textbf{Application of Surrogate Search to METABRIC Breast Cancer Data.} The Figure illustrates the data set-up to match RNA expression target features from the active set with surrogate candidates from copy number alteration (CNA) data. Breast cancer icon adapted from Servier Medical Art, licensed under CC BY 4.0. Labels include HER2 positivity, the luminal B subtype (defined by gene expression), and triple-negative breast cancer (TNBC).}
  \label{fig:surrogate_biomarker_illustration} 
\end{figure}

\subsection{Data Pre-processing and Model Specification}
To prepare the design matrix $X$ for target selection, we first de-duplicated the set of gene expression (RNA) features. If genes were represented more than once, we retained the maximum expression value within each sample. We then transposed the data into a sample-by-gene matrix, such that each of the 1,980 rows corresponded to a patient and each of the 20,373  features to a gene. Second, we prepared the design matrix $Z$ of copy number alterations (CNA) for the surrogate search. After consolidating duplicate rows and columns, we obtained a total of 22,542 CNA features. We subsequently set all entries with --1 (hemizygous deletion) or +1 (low-level gain) to 0 so that the data would reflect either high-level amplifications or homozygous deletions. We then removed zero- and near-zero-variance features using \texttt{caret}'s default setting. This resulted in a total of 2,856 CNA features included in our analysis. Finally, we used HER2-positivity, Luminal B, and TNBC status as binary outcomes in separate analyses. For example, in the surrogate search for HER2-positivity, the outcome was defined such that 1 indicated a HER2-positive status and 0 indicated otherwise.

To perform the surrogate search, we used logistic Lasso and uniLasso as base learners, fitted exclusively on the RNA gene expression matrix $X$. To select the regularization parameter $\lambda_0$, we used 10-fold cross-validation \citep{bates2024cross}. For the Lasso, we applied the one-standard-error rule, choosing the largest $\lambda_0$ whose cross-validated loss was within one standard error of the minimum. The resulting active features defined the target set. Keeping $\hat{\lambda}_0$ fixed, we subsequently iterated over all target features and evaluated each CNA feature in $Z$ as a potential replacement for the corresponding target, one candidate at a time.

For each surrogate-target pair, we derived the following surrogate score $$
S_{j,k}
= \frac{1}{2}\left[
\frac{\Delta_{j,k} - \min_{\ell \in C_j}\Delta_{j,\ell}}
{\max_{\ell \in C_j}\Delta_{j,\ell} - \min_{\ell \in C_j}\Delta_{j,\ell}}
+ |\rho_{j,k}|
\right],
$$

where $\Delta_{j,k}$ is the difference in cross-validated AUROC
between the full model (including target $j$) and the surrogate
model (including surrogate candidate $k$), normalized by
subtracting the minimum across surrogate candidates and
dividing by the range of values. The resulting score satisfies $0 \leq S_{j,k} \leq 1$.

\subsection{Identifying CNA Surrogates of RNA Targets for Breast Cancer Subtypes}

\begin{figure}[p]
  \centering
  \makebox[\textwidth][c]{\includegraphics[width=1.0\textwidth]{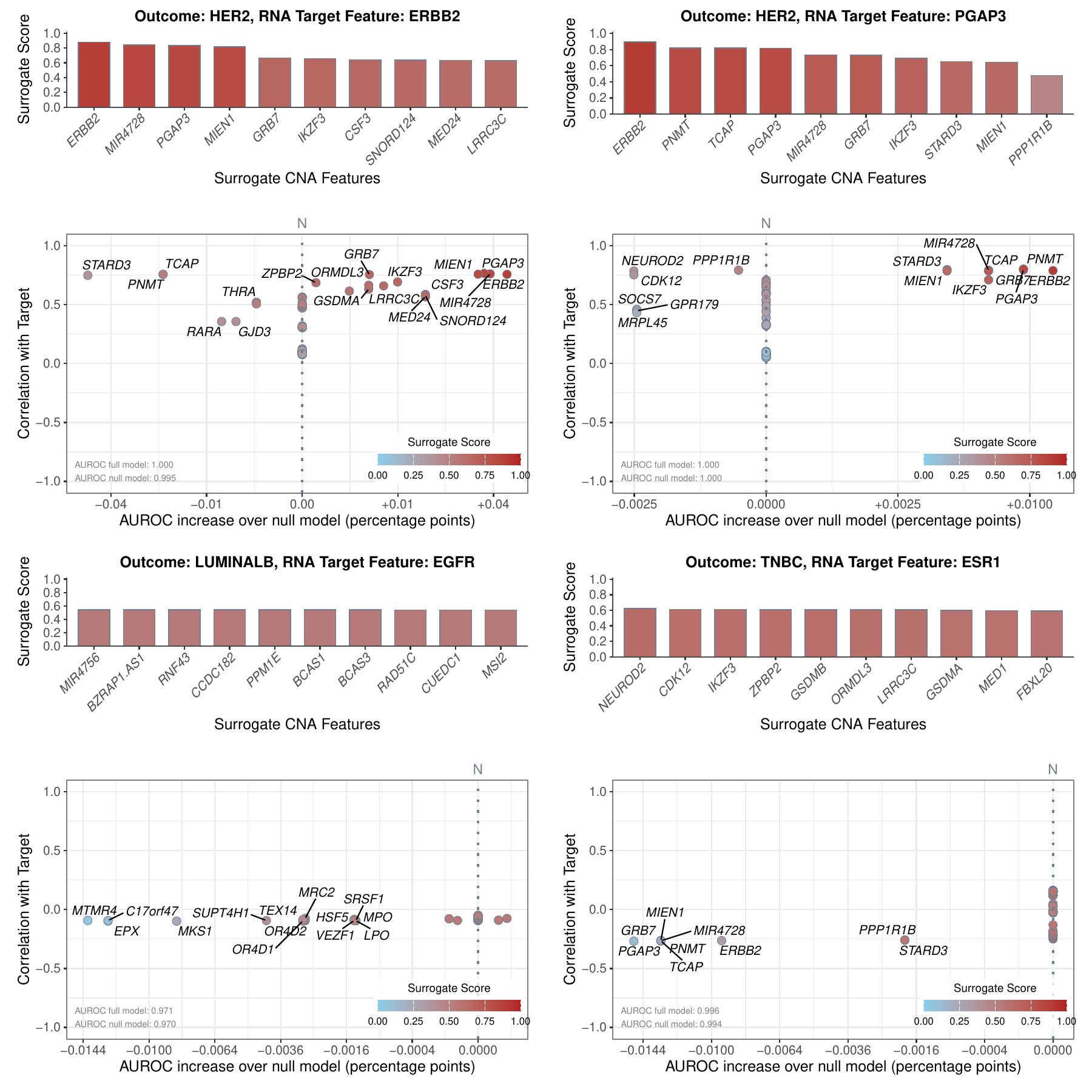}}
  \caption{\textbf{Surrogate Candidates for Breast Cancer Subtype-defining RNA Gene Expression Target Features using the uniLasso.} The figure shows the surrogate search for four target features identified from RNA expression data: ERBB2 (outcome HER2-positivity), \textit{PGAP3} (HER2-positivity), \textit{EGFR} (Luminal B), and \textit{ESR1} (triple-negative breast cancer [TNBC]). The scatter plots show the top hits from the surrogate search using features from copy number alterations (CNA). The surrogate scores were obtained by taking the equally weighted average of min–max-scaled CV performance improvement and the absolute value of the estimated target–candidate correlation. The top 10 candidates are shown in the bar plot.}
\label{fig:surrogate_search_metabric_unilasso} 
\end{figure}

Figure \ref{fig:surrogate_search_metabric_unilasso} shows the results of the surrogate search using the uniLasso as the base model, in which target features are identified from RNA expression data and CNA data are subsequently searched for surrogates. Searches are shown for three different outcomes: HER2 positivity, Luminal B, and triple-negative breast cancer (TNBC), with four targets shown across the three outcomes. Each candidate surrogate is plotted along two axes: its correlation with the target (y-axis) and its potential to improve AUROC over the null model (x-axis). Following the previously described logic, a strong surrogate should therefore be located in the top right corner of the scatter plot. The results for \textit{ERBB2} expression, the proto-oncogene that encodes the HER2 receptor \citep{Slamon_1989}, reveal a rich landscape of strong surrogate candidates, including CNAs in \textit{ERBB2} (the corresponding feature at the genomic level), \textit{MIR4728}, \textit{PGAP3}, and \textit{GRB7}. Additionally, CNAs in \textit{STARD3}, \textit{TCAP}, and \textit{PNMT} lead to performance drops when added to the null model, suggesting that these features may provide information redundant with that of the remaining features in the active set. A similar pattern is visible for \textit{PGAP3}, a gene located on chromosome 17 in close proximity to \textit{ERBB2} and therefore often co-amplified with \textit{ERBB2}. In contrast, the surrogate searches for Luminal B and TNBC reveal weak target–candidate correlations and a much sparser landscape of surrogate hits, with little or no performance recovery. These examples illustrate settings in which CNA features, considered individually, may not be able to recover the signal carried by the selected RNA target features.

Our results also highlight that a naive correlation-based search for surrogate biomarkers may not be sufficient. Across the four surrogate search examples, candidates with comparable target--candidate correlations exhibited clear differences in AUROC. This illustrates that the additional information obtained from evaluating the predictive performance using CV error may improve the surrogate search.

In a next step, we compared these surrogate hits with the results reported in \citet{Houlahan_2025}, specifically Figure 3 (see IC5 subtype), which is enriched for the HER2-positive tumors. Encouragingly, our algorithm recovered several of the reported CNA features, including \textit{ERBB2}, \textit{PGAP3}, \textit{PNMT}, \textit{TCAP}, \textit{STARD3}, \textit{NEUROD2}, \textit{CDK12}, and \textit{PPP1R1B}. Moreover, unlike HER2+ tumours which are dominated by \textit{ERBB2} amplification, the authors describe several recurrent amplification hotspots enriched in Luminal B tumours and broader diffuse genome-wide instability in TNBC, both of which likely dilute the utility of CNA-based features as valid surrogates in these subtypes. These patterns differ from the prominent amplifications of the \textit{ERBB2} region in HER2-positive breast cancer \citep{Houlahan_2025} and may help explain why the surrogate search for different outcomes yields a different picture. In sum, while these biological findings are not new, they suggest that the algorithm was able to identify biologically relevant signals consistent with previously reported genomic patterns.

\section{Discussion}
In this study, we presented a surrogate search algorithm that identifies surrogates for a given target set, drawing candidates from either the original feature set or a different data modality represented by a separate design matrix. Our work is motivated by the observation that, in cancer biology, features associated with the same biological pathway or amplified genomic region may carry similar predictive information. This motivates searching for alternative biomarkers while accounting for the other target features, rather than evaluating feature importance in isolation. Our results suggest that our method can identify such surrogates in both simulation studies and a real-world application to breast cancer.

Identifying surrogates is a fundamental challenge with important practical implications, as choosing among alternatives involves trade-offs in model stability, measurement cost, and feature accessibility. Our study focused specifically on identifying strong surrogates for a given target feature in a multivariate context, i.e. while keeping the remaining active features fixed. We evaluated candidates along two axes: recovery of predictive performance under the target–surrogate substitution, using CV error, and the correlation between targets and surrogates. This distinguishes our surrogate search algorithm from a naive correlation-based search or prior work that focuses primarily on either the equivalence of different feature \textit{sets} that achieve comparable performance within or across model classes, or the evaluation of feature importance, without explicitly mapping individual target--surrogate relationships. 

While our algorithm is applicable beyond biomedicine, our application illustrated a specific use case: as whole-exome/genome sequencing becomes increasingly available in clinical care, identifying DNA-based alternatives to RNA-based markers could broaden access to personalized medicine. Specifically, our algorithm identified CNA features previously reported by \citet{Houlahan_2025} to characterize breast cancer subtypes, including HER2-positive tumors, supporting its ability to recover known subtype-associated biomarkers. As data modalities grow in number and detail, there is an increasing need for principled statistical approaches that identify alternatives to existing, imperfect biomarkers \citep{Doroshow_2021}. The application reflected common real-world challenges, in which the number of features exceeds the sample size, features are highly correlated, and biological signal exists at both the gene expression and DNA levels. A common challenge in these settings is the risk of spurious findings. 

We further developed a selective inference approach based on the polyhedral lemma, tailored to individual target–surrogate swaps and accounting for variability in target selection. This approach may be particularly valuable in settings with many weak predictors, where the target selection may be highly variable. False-positive target selection then risks propagating through the surrogate search. Our simulations suggest that these approaches offer a safeguard for this, but the confidence intervals of the selective inference approaches were wider than those of the naive approach.

Our study has several limitations. First, the use of a linear model offers interpretability and facilitates statistical inference, but may prove less useful in settings with complex, nonlinear feature-outcome relationships. Second, because the algorithm evaluates one surrogate feature at a time, the search can become computationally expensive for large target-surrogate candidate pools. This may become particularly acute when searching for pairs of surrogates. For example, with 50 candidate features, the algorithm would need to evaluate $\binom{50}{2}=1{,}225$ feature pairs per target. The gradient-based filter presented in Algorithm \ref{alg:KKT} may improve computational feasibility in such settings. However, because it leverages the residuals from the full model, it may not offer a filtering criterion that is tailored to each target-surrogate candidate search. Since this filtering criterion relies on the residuals of the full model, a strong surrogate for a given target may be filtered out if it is nearly orthogonal to the residual vector.
Third, although selective inference helps protect against spurious findings, its wider confidence intervals may limit the ability to detect informative surrogates when the sample size is limited.  Our selective inference approach quantified each surrogate feature’s conditional association with the outcome through its coefficient, rather than its incremental contribution to predictive performance. As argued earlier, conducting selective inference on the coefficients may be more sensitive, especially in settings with many covariates in the active set, where the contribution of an individual surrogate to predictive performance may be difficult to detect. While such inference on the surrogate coefficient is useful, it does not directly assess whether replacing the target with the surrogate fully recovers the predictive performance of the original model. Our selective inference approach also did not cover settings where the uniLasso or a survival model (Cox Lasso) are used as base learners.  Finally, a candidate may share predictive information with several active features. Evaluating replacements one target at a time may not fully characterize these relationships, especially when a surrogate is a weak substitute for many targets, or help replace an entire signature by a surrogate signature.

Future work may focus on identifying sets of surrogates for a single target when predictive signal is distributed across multiple features. This may be particularly relevant in cancer biology, where a gene’s expression may reflect the combined effects of alterations in the gene itself and its transcriptional regulators. While our results do not include such settings, our surrogate search algorithm is able to search for pairs of features instead of singletons. Applying the surrogate search algorithm beyond biomarker discovery could help assess its value across other disciplines.

\section*{Acknowledgments}
M.Sc. was supported by a Stanford HAI Data Science Scholarship, the MAC3 Computing in Precision Health Fellowship, and a Translational Research and Applied Medicine (TRAM) pilot grant. M.W.S. was supported by a Stanford HAI Data Science Scholarship and the MAC3 Fellowship. K.E.H. was supported by a Canada Research Chair Award (CRC-2024-00022). We thank Isabella Lazarov for her contributions during the early stages of this project.

\textbf{Use of Generative AI:} Claude (Anthropic) and GPT 6 (OpenAI) were used to assist with the development of some of the code, for editing purposes, and to check for consistency.

\section*{Data and Code Availability}
All data, including RNA gene-expression, genomic copy number, clinical and histo-pathologic information are available via cBioPortal https://www.cbioportal.org/datasets. The code for the statistical analysis will be made available upon publication.

\begingroup
\setstretch{1}
\setlength{\parskip}{0pt}
\setlength{\bibsep}{6pt}

\bibliographystyle{abbrvnat}
\bibliography{bibliography} 
\endgroup

\clearpage
\newpage
\appendix

\section*{Appendix}

\begin{figure}[H]
  \centering
  \makebox[\textwidth][c]{\includegraphics[width=1.0\textwidth]{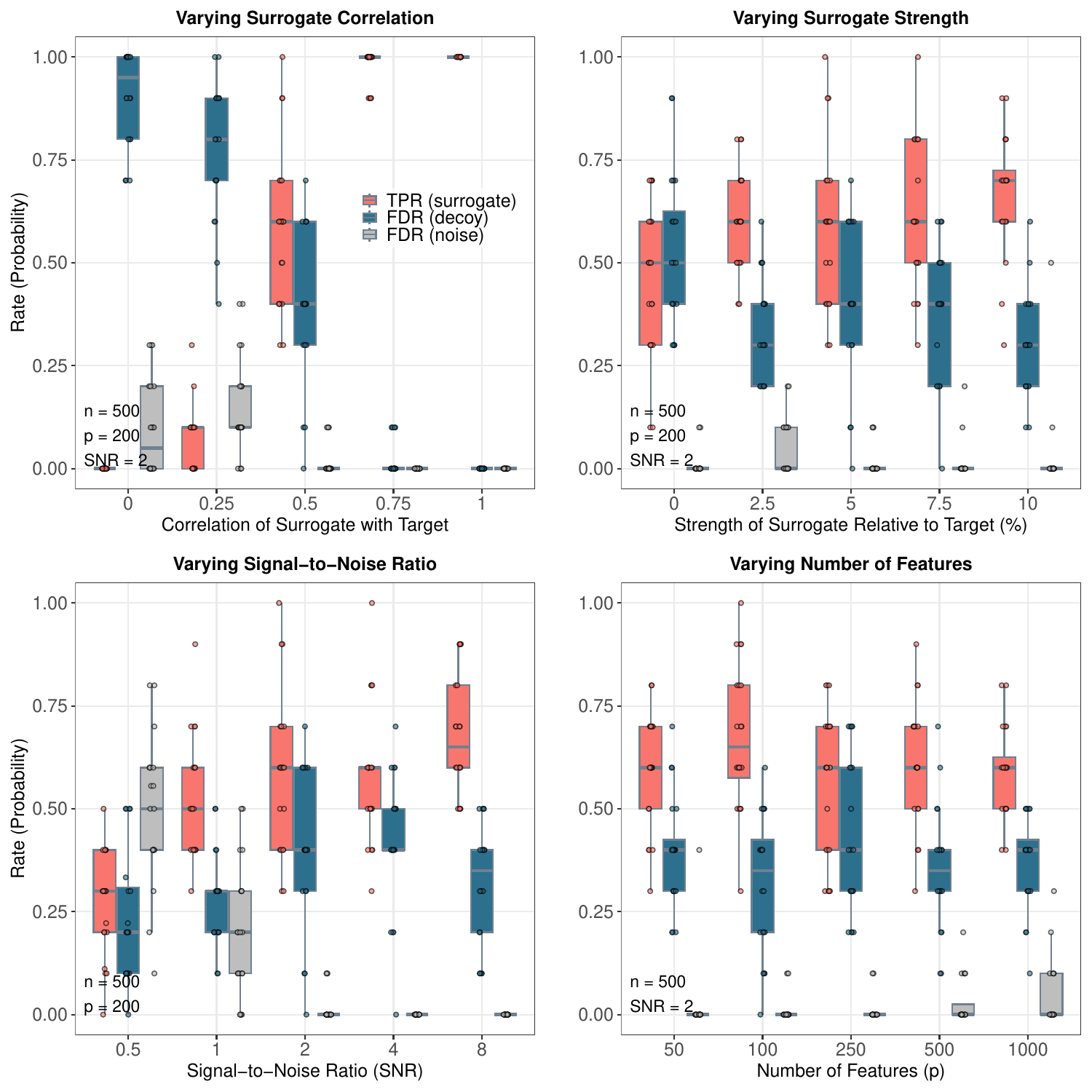}}
  \caption{\textbf{Numeric Simulation of Surrogate Feature Discovery using the uniLasso.} The figure shows the true positive rate (TPR) and false discovery rate (FDR) when varying the target-surrogate correlation, the predictive strength of the surrogate, the SNR, and the number of features. Each experiment is repeated 20 times on a sample size of n = 500 and with a constant correlation between target and decoy of $\rho_d = 0.5$ and a surrogate strength (magnitude of coefficient) that is between 0 and 10\% of the strength of its target feature.}
\label{fig:surrogate_search_simulation_unilasso} 
\end{figure}

\begin{figure}[H]
  \centering
  \makebox[\textwidth][c]{\includegraphics[width=1.0\textwidth]{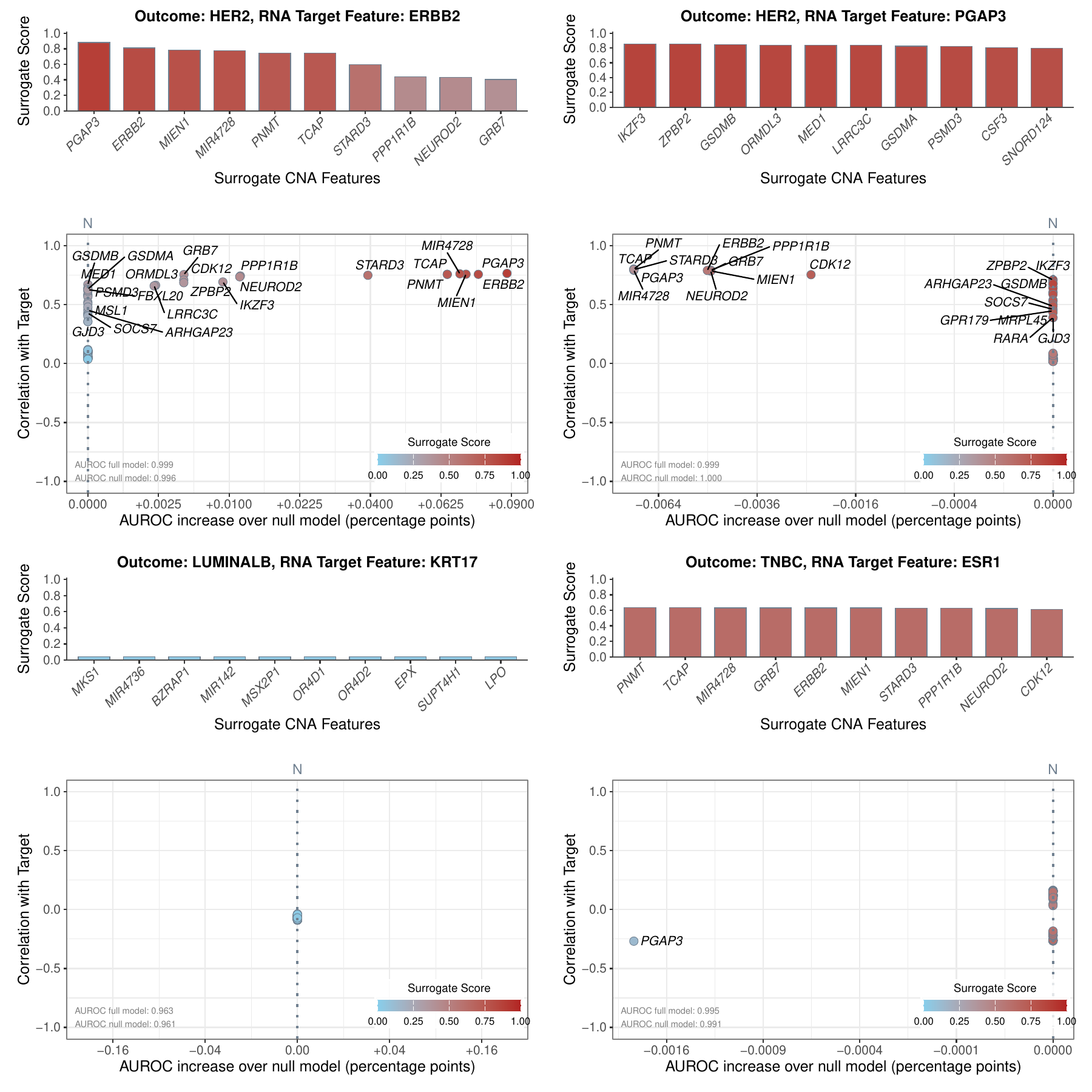}}
  \caption{\textbf{Surrogate Candidates for Breast Cancer Subtype-defining RNA Gene Expression Target Features using the Lasso}. The figure shows the surrogate search for four target features identified from RNA expression data: ERBB2 (outcome HER2-positivity), PGAP3 (HER2-positivity), KRT17 (Luminal B), and ESR1 (triple-negative breast cancer [TNBC]). The scatter plots show the top hits from the surrogate search using features from copy number alterations (CNA). The surrogate score combines performance recovery, measured by AUROC, with target–surrogate correlation. To select the target features the Lasso was tuned using 10-fold cross-validation and the 1se-rule applied to select the hyperparameter $\lambda$. The surrogate scores were obtained by taking the equally weighted average of min–max-scaled CV performance improvement and the absolute value of the estimated target–candidate correlation. The top 10 candidates are shown in the bar plot.}
\label{fig:surrogate_search_metabric_lasso} 
\end{figure}

\end{document}